\documentclass[conference]{IEEEtran}
\ifdefined\XeTeXversion
  \usepackage[OT1]{fontenc}
\fi
\usepackage{times}
\usepackage[numbers]{natbib}
\usepackage{multicol}
\usepackage{graphicx}
\usepackage{amsmath,amsfonts,booktabs}
\usepackage[bookmarks=true]{hyperref}
\hypersetup{hidelinks,pdftitle={MimicPhys: Execution-Aware Video Motion Capture for Humanoids with a Differentiable World Model},pdfauthor={Zejian Kang, Mingyu Ma, Zekai Chen, Boyang Shen, Jianjie Zhang, Fan Zhou, Yeqiang Wang, Wentao Yang, Chentao Shen, Xiangbo Wang, Jinxiang Chai, Xiangru Huang}}

\begin{document}
\title{\LARGE MimicPhys: Execution-Aware Video Motion Capture\\for Humanoids with a Differentiable World Model}
\author{\begin{minipage}{\textwidth}
\centering
{\fontsize{11pt}{13pt}\selectfont
Zejian~Kang\textsuperscript{1,2,*}\enspace
Mingyu~Ma\textsuperscript{3,*}\enspace
Zekai~Chen\textsuperscript{4}\enspace
Boyang~Shen\textsuperscript{5}\enspace
Jianjie~Zhang\textsuperscript{6}\enspace
Fan~Zhou\textsuperscript{7}\\[2pt]
Yeqiang~Wang\textsuperscript{8,9}\enspace
Wentao~Yang\textsuperscript{1,2}\enspace
Chentao~Shen\textsuperscript{2,1}\enspace
Xiangbo~Wang\textsuperscript{2,10}\enspace
Jinxiang~Chai\textsuperscript{7}\enspace
Xiangru~Huang\textsuperscript{2,\ensuremath{\dagger}}\par}
\vspace{5pt}
{\small
\textsuperscript{1}Zhejiang University\quad
\textsuperscript{2}Westlake University\quad
\textsuperscript{3}Northwestern Polytechnical University\\
\textsuperscript{4}Beijing Institute of Technology\quad
\textsuperscript{5}Huazhong University of Science and Technology\quad
\textsuperscript{6}Rendora LLC\\
\textsuperscript{7}Xmov\quad
\textsuperscript{8}Shanghai Jiao Tong University\quad
\textsuperscript{9}Shanghai Innovation Institute\quad
\textsuperscript{10}Hangzhou Dianzi University\par}
\vspace{4pt}
{\small \textsuperscript{*}Equal contribution.\quad
\textsuperscript{\ensuremath{\dagger}}Corresponding author: \href{mailto:huangxiangru@westlake.edu.cn}{huangxiangru@westlake.edu.cn}\par}
\end{minipage}}
\IEEEoverridecommandlockouts
\makeatletter
\IEEEaftertitletext{%
  \begin{minipage}{\textwidth}
  \centering
  \includegraphics[width=.93\textwidth]{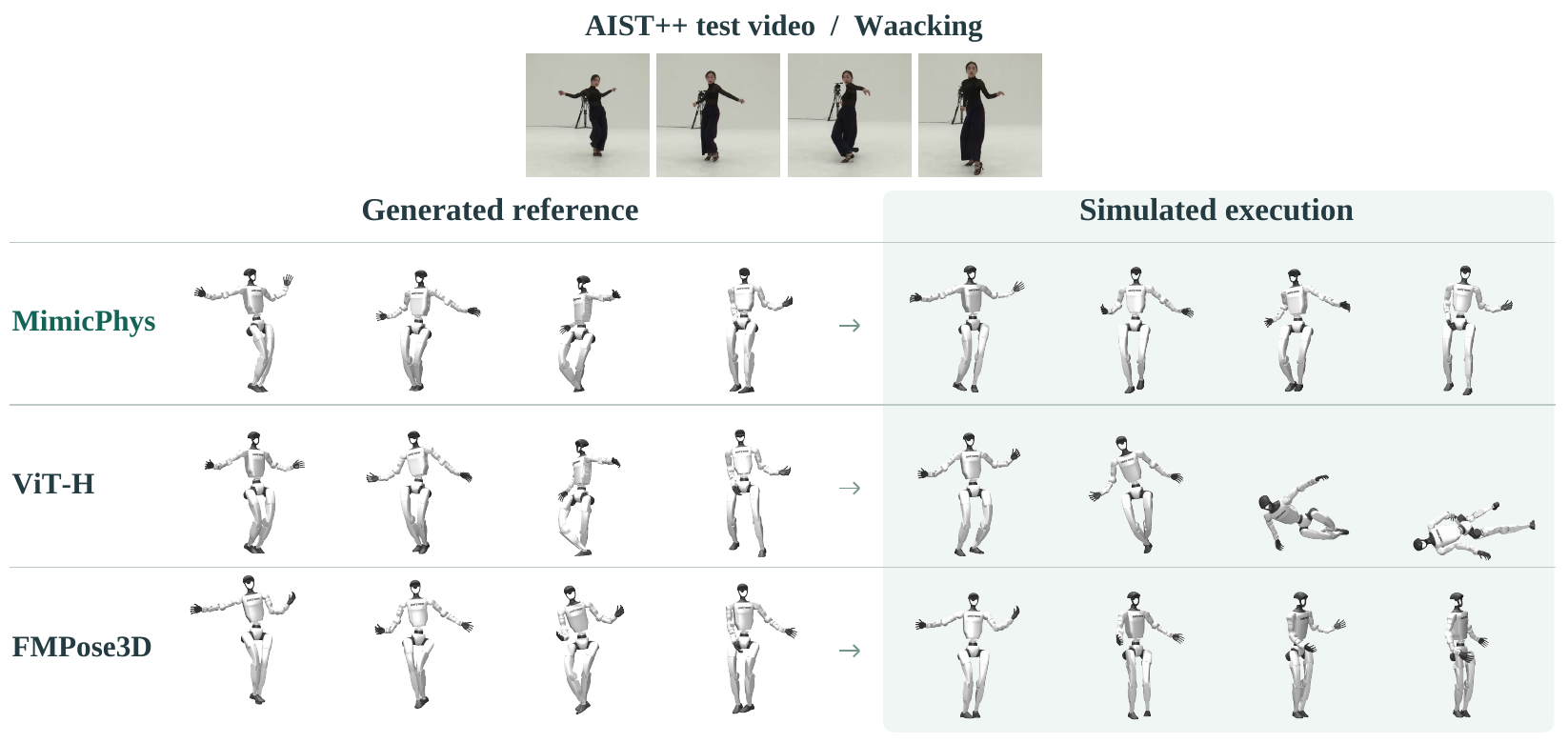}\par
  \def\@captype{figure}%
  \caption{MimicPhys tracks the dancer's extended forearm and stays upright. The four video frames set the order for both the generated G1 references (left) and their execution in MuJoCo Warp (right). FMPose3D lowers its hand in the final pose and ViT-H falls.}\label{fig:teaser}
  \end{minipage}\par\medskip}
\makeatother
\maketitle

\begin{abstract}
Monocular motion capture recovers 3D human movement from video, providing whole-body demonstrations that humanoid robots can imitate. The robot's controller tracks a reference motion, a sequence of target poses inferred from the video. Even when the targets match the person in the video, the robot can miss a gesture or fall. Each action changes the state from which the controller tracks the next pose, so a later error can originate in an earlier target. MimicPhys uses a differentiable world model to predict the motion produced by a fixed controller. We compare predicted poses with synchronized motion capture and propagate pose and balance losses through the controller and world model to the video generator's output layer. The same losses train RefHead, a plug-and-play adapter for each external generator's exported G1 motion. In MuJoCo Warp tests on 451 held-out dance clips from AIST++, MimicPhys achieves 8.438\,cm pelvis-local link error, 6.1\% below the best baseline, and ties for the fewest falls. RefHead reduces executed joint-angle and local link-position errors for all eight external generators.
\end{abstract}
\begin{figure*}[t]
\centering\includegraphics[width=.97\textwidth]{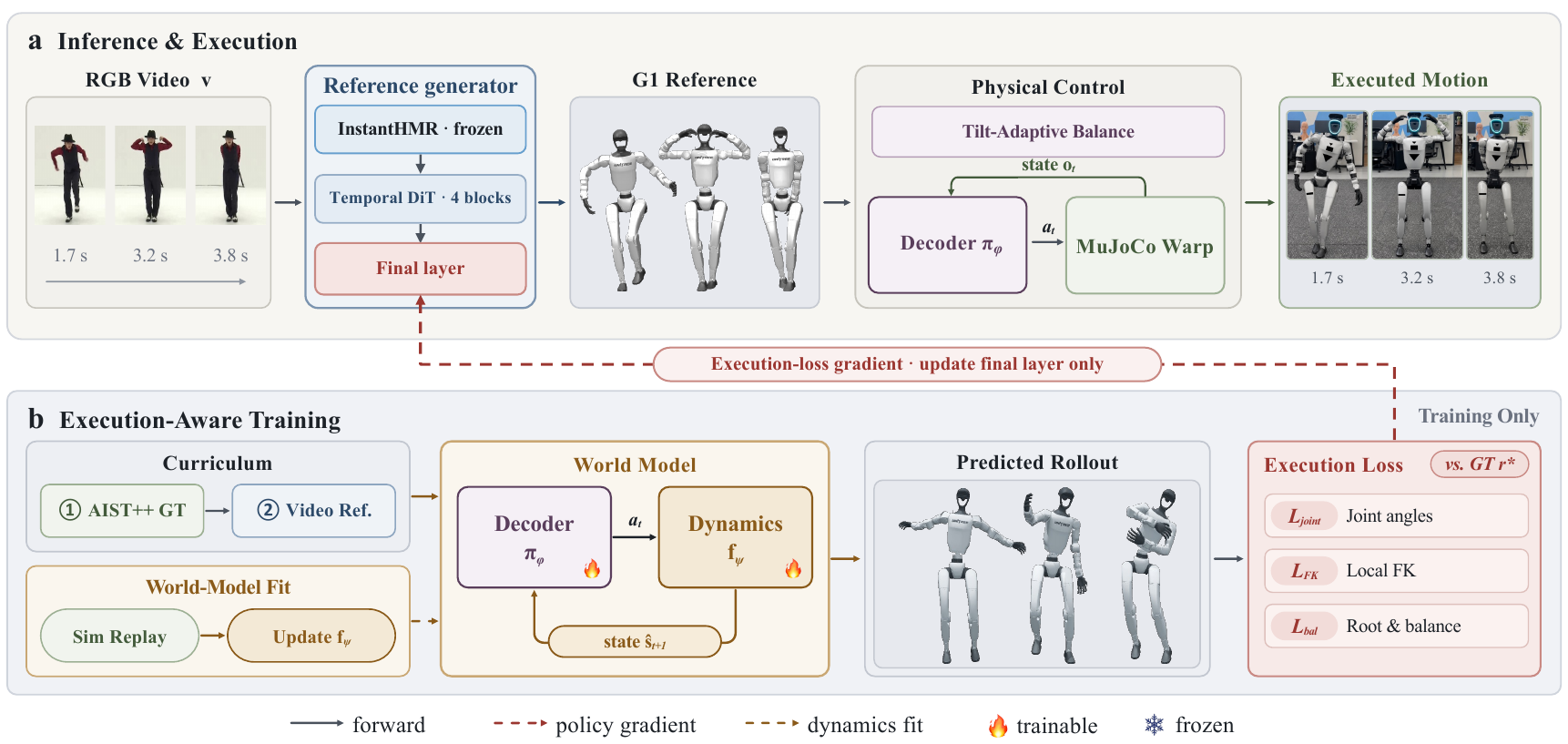}
\caption{MimicPhys learns from the pose reached after tracking. (a) At inference, the tracker follows the video reference. The top-right photographs show a physical G1 demonstration. All quantitative results use MuJoCo Warp. (b) During the 20-step reference update, gradients pass through the fixed tracker and dynamics to the final DiT layer. The decoder flame denotes an earlier motor-adaptation stage. Dynamics are fitted separately to simulator replay.}\label{fig:method}
\end{figure*}

\section{Introduction}
Monocular motion capture recovers a person's 3D movement from an ordinary video~\cite{wham}. This gives humanoid robots a source of whole-body demonstrations. A robot can mirror a person's movements in real time~\cite{humanplus} or learn from recordings of everyday activities~\cite{videomimic2025}.

To imitate a movement, a humanoid controller tracks a \emph{reference motion}, a sequence of target pelvis poses and joint angles. Existing methods obtain these targets by retargeting human motion recovered from video~\cite{videomimic2025} or by predicting robot poses and foot contacts directly~\cite{beyond}. ViT-H also uses tracking outcomes to rank candidate references~\cite{vith2026}. Even when a reference closely matches the movement in the video, the robot may lower a hand that should stay raised or even fall while tracking the reference (Fig.~\ref{fig:teaser}).

To reduce these errors, MimicPhys trains the video generator on the motion its references are predicted to produce. Tracking one target changes the posture and balance from which the robot attempts the next, so correcting a later error may require revising an earlier target. A differentiable world model predicts how a fixed controller will execute the reference. We compare the predicted poses with synchronized motion capture and propagate pose and balance losses back through the predicted motion to update the generator's output layer.

Because these gradients pass through the reference poses, they can also guide corrections to poses exported by other generators. RefHead is a plug-and-play adapter that learns these corrections from the same execution feedback while the original generator stays fixed.

Our contributions are threefold.

\noindent (1) MimicPhys trains a video generator's output layer by differentiating execution errors through a world model and a fixed tracker.

\noindent (2) RefHead makes this supervision available to existing generators through a plug-and-play adapter trained for each frozen generator.

\noindent (3) On 451 held-out AIST++ clips in MuJoCo Warp, MimicPhys achieves the lowest error on all six tracking metrics and ties for the fewest falls (2/451). RefHead reduces executed joint-angle and local link-position errors for all eight external generators relative to their original outputs.

\section{Related Work}
\paragraph{Recovering motion from video}
InstantHMR estimates a human mesh per image~\cite{instant}. WHAM refines global motion from foot contact~\cite{wham}, while GVHMR recovers motion in gravity-aligned coordinates~\cite{gvhmr2024}. FMPose3D, PoseMamba and MotionAGFormer lift image keypoints to 3D using flow matching, state-space models and graph attention, respectively~\cite{fm,mamba,motion}. These estimates can be retargeted to G1. BeyondRetarget predicts robot poses and contacts directly~\cite{beyond}, and VideoMimic reconstructs the performer and scene for contact-aware imitation~\cite{videomimic2025}. 

\paragraph{Learning from physical execution}
DeepMimic learns a policy to track motion capture~\cite{deepmimic}, HumanPlus learns humanoid shadowing~\cite{humanplus}, and SimPoE uses simulated character control to estimate human pose from video~\cite{simpoe}. ViT-H uses tracking outcomes to supervise a generator through preferences~\cite{vith2026}. SuperMimic learns differentiable humanoid dynamics for control~\cite{super}. We use differentiable dynamics with synchronized motion capture to train the video reference itself.

\section{MimicPhys}
To train the reference generator, we let a fixed tracker choose each action and a world model predict G1's next state. We differentiate pose errors over 20 such steps to update the generator's final layer (Fig.~\ref{fig:method}). Evaluation runs the tracker in MuJoCo Warp.

\begin{table*}[t]\centering\footnotesize
\caption{G1 tracking on 451 AIST++ test clips}\label{tab:main}
\setlength{\tabcolsep}{2pt}
\begin{tabular*}{\textwidth}{@{\extracolsep{\fill}}lrrrrrrr@{}}\toprule
Reference generator & Local FK\,$\downarrow$ & Fall rate\,$\downarrow$ & Joint MAE\,$\downarrow$ & Global body\,$\downarrow$ & Local link vel.\,$\downarrow$ & Root XY vel.\,$\downarrow$ & Pelvis height\,$\downarrow$ \\
 & cm & \% & rad & cm & m/s & m/s & cm \\ \midrule
FMPose3D (CVPR 2026)~\cite{fm} & 12.416 & 8.43 & 0.2876 & 44.014 & 0.795 & 0.497 & 6.506 \\
InstantHMR (arXiv 2026)~\cite{instant} & 12.045 & \textbf{0.44} & 0.2794 & 34.709 & 0.770 & 0.420 & 5.907 \\
MotionAGFormer-B (WACV 2024)~\cite{motion} & 11.266 & 4.21 & 0.2544 & 36.743 & 0.728 & 0.439 & 5.782 \\
PoseMamba-L (AAAI 2025)~\cite{mamba} & 10.166 & \underline{2.22} & 0.2258 & \underline{33.810} & 0.690 & \underline{0.417} & 5.962 \\
VideoMimic (CoRL 2025)~\cite{videomimic2025} & 9.748 & 3.10 & 0.2086 & 42.906 & 0.725 & 0.488 & 4.825 \\
ViT-H (arXiv 2026)~\cite{vith2026} & 9.404 & 2.66 & 0.1941 & 40.378 & 0.701 & 0.469 & 4.638 \\
GVHMR (SIGGRAPH Asia 2024)~\cite{gvhmr2024} & 9.209 & 2.66 & 0.1896 & 36.931 & 0.668 & 0.435 & \underline{4.621} \\
BeyondRetarget Base (arXiv 2026)~\cite{beyond} & \underline{8.988} & 2.88 & \underline{0.1843} & 34.233 & \underline{0.642} & 0.421 & 4.743 \\
MimicPhys (ours) & \textbf{8.438} & \textbf{0.44} & \textbf{0.1784} & \textbf{31.105} & \textbf{0.626} & \textbf{0.382} & \textbf{4.437} \\
\bottomrule\end{tabular*}
\end{table*}

\subsection{From video to closed-loop execution}
To supervise the robot at each video timestamp, we map synchronized motion capture to a G1 target $r_t^*=(p_t^*,u_t^*,q_t^*)$, with pelvis position, a pelvis quaternion and 29 joint angles. InstantHMR extracts features from each video frame. A four-block temporal diffusion transformer (DiT)~\cite{dit} processes the sequence jointly, decoding hidden features $h_n^{(m)}$ at frame $n$ and denoising iteration $m$ into a normalized pose,
\begin{equation}
 \widehat y_n^{(m)}=W\operatorname{LN}(h_n^{(m)})+b,\qquad m=4,3,2,1 .
 \label{eq:readout}
\end{equation}
The four iterations share $W\in\mathbb R^{36\times192}$ and $b\in\mathbb R^{36}$. We undo normalization, interpolate the pose sequence to the controller's 50\,Hz clock and refine the joints using visual poses and their differences. From this reference $r=G_{W,b}(v)$, encoder $C$ builds commands $c_i=[C(r)]_i$ using joint velocities and a sequence summary. The tracker uses observation history $o_i$ and tilt feedback to choose an action. MuJoCo Warp advances the state,
\begin{equation}
 a_i=\pi_\phi(c_i,o_i),\qquad s_{i+1}=\mathcal S(s_i,a_i).
 \label{eq:loop}
\end{equation}
We compare the pose reached in $s_{i+1}$ with $r^*_{i+1}$ at the same instant.

\subsection{Learning from predicted execution}
To measure how one tracking command affects later poses, we initialize a window of $H=20$ control steps at tick $t$ with a simulator state, observation history and parameters $\xi$ recorded during execution. Differentiable dynamics $f_\psi$ predict the state used by the next control decision,
\begin{equation}
\begin{aligned}
 \hat a_i&=\pi_\phi(c_i,\hat o_i),\qquad
 \hat s_{i+1}=f_\psi(\hat s_i,\hat a_i;\xi),\\
 \hat o_{i+1}&=U(\hat o_i,\hat s_{i+1},\hat a_i;\xi).
\end{aligned}
\label{eq:roll}
\end{equation}
$U$ drops the oldest observation and appends one computed from the predicted state and the action just taken. We sample five valid windows per trajectory, favoring starts and pre-fall windows.

\paragraph{How a later error reaches an earlier command}
Combine state and history into $x_i=(\hat s_i,\hat o_i)$ and write Eq.~\eqref{eq:roll} as $x_{i+1}=F(x_i,c_i)$. Along this rollout, let $A_i=\partial F/\partial x_i$, $B_i=\partial F/\partial c_i$ and $J_i=\partial c_i/\partial\eta$, where $\eta=(W,b)$. A pose loss $\ell_k$ at tick $k>i$ gives
\begin{equation}
\begin{aligned}
 \nabla_{c_i}\ell_k &= B_i^\top A_{i+1}^\top\cdots A_{k-1}^\top\nabla_{x_k}\ell_k,\\
 \nabla_{\eta}\ell_k &= \sum_{i=t}^{k-1}J_i^\top\nabla_{c_i}\ell_k .
\end{aligned}
\label{eq:credit}
\end{equation}
For the next pose, the Jacobian product reduces to $B_i^\top$. For later poses it also includes each intervening tracker response. Gradients~\cite{dreamer} pass through $C$ and the four denoising iterations to $\eta$ with tracker and dynamics weights fixed.

\paragraph{What the rollout scores}
For a pose $y$, let $p(y)$ and $R_z(y)$ denote pelvis position and yaw rotation. We compare each link $j$ in its own pose's pelvis frame,
\begin{equation}
 P_j(y)=R_z(y)^\top\big(\operatorname{FK}_j(y)-p(y)\big).
 \label{eq:local-frame}
\end{equation}
At offset $k$, $\Delta q_k$ and $\Delta P_{kj}$ are predicted minus target angles and local positions. We score angles every step and $J=13$ links at $\mathcal K=\{4,8,12,16,20\}$,
\begin{equation}
 \begin{aligned}
 L_q&=H^{-1}\sum_{k=1}^{H}\rho_{.12}(\Delta q_k),\\
 L_{\rm FK}&=(|\mathcal K|J)^{-1}\sum_{k\in\mathcal K}\sum_{j=1}^J\|\Delta P_{kj}\|_2 .
 \end{aligned}
 \label{eq:track}
\end{equation}
$\rho_\beta$ averages smooth L1 with transition $\beta$ over its coordinates. To capture brief instability, $T_4$ averages the four largest values over time. With pelvis upright cosine $g_k$ and height $z_k$ in meters, we penalize
\begin{equation}
 \begin{aligned}
 d_k&=\max_j\big([q^{\min}_j+.025-\hat q_{kj}]_+
                  +[\hat q_{kj}-q^{\max}_j+.025]_+\big),\\
 L_{\rm tail}&=7T_4\big([.93-g_k]_++2[.69-z_k]_+\big)+11T_4(d_k).
 \end{aligned}
 \label{eq:balance}
\end{equation}
Here $[z]_+=\max(0,z)$ and the joint margin is in radians. $L_{\rm roll}$ combines $7L_q+9L_{\rm FK}+L_{\rm tail}$ with terms for joint displacement, root motion, global link positions, height, orientation and per-step balance.

\paragraph{Keeping the reference tied to the video}
Let $r^0$ be the original prediction and $\langle \cdot\rangle_{\mathcal V}$ the mean over valid control ticks. We minimize
\begin{equation}
\begin{aligned}
 L_{\rm adapt}&=L_{\rm roll}+.025L_{\rm act}+2L_{\rm anchor}+.4L_{\rm ref},\\
 L_{\rm anchor}&=\tfrac{1}{36}\big\langle\|r_i-r_i^0\|_2^2\big\rangle_{\mathcal V},\\
 L_{\rm ref}&=\big\langle\rho_{.08}(q_i-q_i^*)\big\rangle_{\mathcal V}.
\end{aligned}
\label{eq:adapt}
\end{equation}
$L_{\rm act}=\rho_{.3}(\hat a_t-a_t^{\rm rec})$ anchors the window's first action to replay. $L_{\rm anchor}$ preserves the original gesture while $L_{\rm ref}$ ties its joint angles to the demonstration. Validation selects among four epochs of readout updates.

\paragraph{Fitting dynamics to simulator replay}
To fit the dynamics, we replay six recorded actions from a recorded state and compare each prediction $\tilde s_k$ with the observed state,
\begin{equation}
 L_{\rm fit}=\tfrac16\sum_{k=1}^{6}D_{\rm norm}(\tilde s_k,s_k^{\rm rec})
                 +.05L_{\rm term}.
 \label{eq:fit}
\end{equation}
$D_{\rm norm}$ is normalized squared state error. $L_{\rm term}$ is binary cross-entropy on termination labels, with positive weight 8. Each minibatch fits dynamics and termination on replay, then freezes both for Eq.~\eqref{eq:adapt}. Initialization uses a ridge readout fitted on 50,979 frames, then 22-step training for the final transformer block, visual readout and feedback head. One epoch of 24-step rollouts on AIST++ motion capture adapts the motor decoder shared by all methods in Table~\ref{tab:main}.

\subsection{Post-training an exported reference}
To apply Eq.~\eqref{eq:adapt} to an external generator, we freeze its weights and place a temporal residual network $H_\omega$ (RefHead) between its exported G1 poses and the tracker. At tick $i$ it reads the exported 36-coordinate pose $r_i^0$ and its scaled frame difference, $e_i=\operatorname{clip}(15(r_i^0-r_{i-1}^0),-4,4)$, with $e_1=0$. The width-96 convolutions predict a bounded correction $d=\tanh H_\omega([r^0,e])$. With frames indexed from one, the corrected sequence is
\begin{equation}
\begin{aligned}
 p_{i,xy}&=p^0_{i,xy}+.003\sum_{n=2}^{i} d_n^{xy},&
 p_{i,z}&=p^0_{i,z}+.045d_i^z,\\
 q_i&=q_i^0+.17d_i^q,& u_i&=u_i^0 .
\end{aligned}
\label{eq:refhead}
\end{equation}
Horizontal corrections accumulate from the starting position. Height and joint corrections are bounded by 4.5\,cm and 0.17\,rad. Each adapter initially reproduces its input and learns its own $\omega$ with Eq.~\eqref{eq:adapt}.

\section{Experiments}
\subsection{Experimental setup}\label{sec:aist_protocol}
\paragraph{Data and baselines}
We split AIST++~\cite{aist} by motion group into 841 training, 70 validation and 451 eligible test clips. After applying the dataset ignore list, we take the central four seconds from camera c01 with synchronized motion capture for each test sequence across ten genres. We train baseline task networks from random initialization on the same split and select checkpoints on validation. InstantHMR, FMPose3D, PoseMamba-L and MotionAGFormer-B outputs are retargeted to G1. BeyondRetarget predicts G1 poses and contacts from frozen HMR2 features. ViT-H and GVHMR use their released temporal backbones with G1 heads. Our flat-ground VideoMimic uses landmark and contact predictions for inverse kinematics, omitting scene reconstruction and self-collision optimization. The ViT-H, GVHMR and VideoMimic adaptations train for 24 epochs with frozen InstantHMR features.

\paragraph{Selection and scoring}
Eligible MimicPhys checkpoints complete all 70 validation clips in both nominal and perturbed conditions and preserve nominal joint MAE and local FK relative to initialization. Ranking by worst normalized validation metric, then by mean, selects epoch two. All methods use the same frozen tracker and neutral G1 start in MuJoCo Warp for up to 200 steps at 50~Hz. Fall time is the first of five consecutive ticks with base height below 0.47~m or upright cosine below 0.48.

Fall rates cover all 451 clips. We average pose errors within each clip up to the earliest termination among the compared methods, then weight clips equally. Table~\ref{tab:main} thus uses 83,789 transitions shared by all nine systems. Local FK measures the mean position error of 13 links in pelvis coordinates. Global body error aligns only the initial horizontal position and heading. Paired 95\% confidence intervals (CIs) use 20,000 clip-level bootstrap samples.

\subsection{Accuracy under the shared tracker}
MimicPhys has the lowest error on all six tracking metrics (Table~\ref{tab:main}). Relative to BeyondRetarget Base, the closest baseline on local FK, error drops from 8.988 to 8.438~cm (6.1\%) and joint MAE from 0.1843 to 0.1784~rad. InstantHMR and MimicPhys each fall twice (0.44\%). The FK advantage persists over all 200 transitions of the 437 clips completed by both MimicPhys and BeyondRetarget, with a mean reduction of 0.569~cm (95\% CI 0.458 to 0.686) and a joint MAE reduction of 0.0060~rad (0.0046 to 0.0074). All eight pairwise comparisons retain a positive local FK gain on jointly completed clips. Although InstantHMR matches the MimicPhys fall rate, its mean pelvis-local link error is 3.607~cm higher on the common test frames.

\begin{figure}[!tb]\centering
\includegraphics[width=\columnwidth]{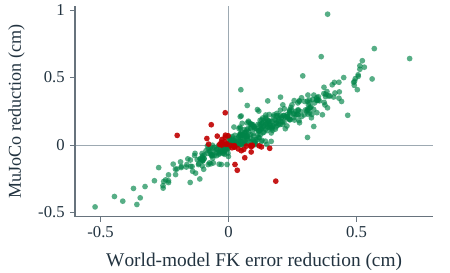}
\caption{Predicted and measured reductions in local FK error over 20 steps. Each point represents one test clip. Green marks agreement on the direction of change.}\label{fig:world-model-direction}
\end{figure}

\paragraph{Does the world model predict which correction helps?}
For each test clip, we execute an original reference and its RefHead correction from the same state and controller history. Over 20 steps, the world model predicts the direction of FK change measured in MuJoCo Warp on 412/451 clips (91.4\%). Always predicting improvement gives 69.8\%. Over up to 200 steps without a state refresh, agreement drops to 64.5\%, near the corresponding 64.7\% baseline (Fig.~\ref{fig:world-model-direction}).

\subsection{What does execution supervision contribute?}
\begin{figure}[!tb]\centering
\includegraphics[width=\columnwidth]{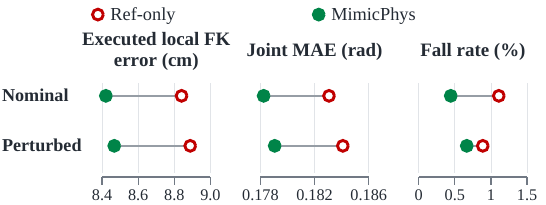}
\caption{Reference-only training and the complete MimicPhys procedure on 451 nominal and perturbed test clips. Errors use the valid prefix shared by each pair.}\label{fig:post-training}
\end{figure}

After the shared 16-epoch visual warm-up, the reference-only control trains the DiT and correction head against synchronized G1 poses and skips the execution-fitted initialization. Figure~\ref{fig:post-training} compares the complete procedures with validation-selected weights and a common frozen tracker. Nominal test FK drops from 8.840 to 8.421~cm (95\% CI for the reduction, 0.335 to 0.506), and falls from five to two. For the perturbed condition, we offset bilateral hip and ankle roll by $+0.24$ and $-0.14$ rad at ticks 15--24 and reverse both signs at ticks 108--117. Under perturbation, FK drops from 8.888 to 8.468~cm (0.348 to 0.495), and falls from four to three.

\paragraph{Reference accuracy versus executed accuracy}
We score generated and executed joint angles against motion capture at matched times. Compared with reference-only training, MimicPhys has higher reference MAE yet lower executed MAE on 317/451 nominal clips (70.3\%) and 328/451 perturbed clips (72.7\%). Reference accuracy ranks the two methods in reverse on these clips.

\paragraph{Isolating the final update}
To isolate output-layer post-training, we track the references generated before and after that stage. On 89,452 shared nominal test transitions, joint MAE falls from 0.179056 to 0.178335~rad, local FK from 8.568 to 8.411~cm, and the fall count from nine to two. A separate validation ablation switches off only the gradient from predicted execution, retaining joint-reference, anchor and first-action losses with matched initialization, replay and batches. At epoch two, enabling this gradient reduces nominal FK by 0.057~cm (95\% CI $-0.097$ to 0.203). This interval includes zero. Only the branch with execution gradients meets the validation criteria in four epochs.

\paragraph{When should the rollout receive supervision?}
We keep the 20-step prediction horizon and supervise either the first predicted pose alone or the full window. At the matched second epoch, full-window supervision reduces validation local FK from 8.060 to 7.706~cm under nominal conditions and from 8.079 to 7.843~cm under perturbation. Perturbed falls drop from two to zero, while joint MAE changes from 0.16076 to 0.16102~rad. The first-step version does not qualify for testing.

\paragraph{Where should the gradient go?}
From the same initialization, we update RefHead, the final DiT layer or the full 2.54-million-parameter DiT for four epochs with the same loss and AdamW learning rate of $3.5\times10^{-4}$. Table~\ref{tab:update-scope} shows the selected RefHead and output-layer checkpoints alongside full DiT tuning at epoch two. MAE (rad) and local FK (cm) use the prefix shared by the initialization and all evaluated checkpoints. Every full-network checkpoint fails at least one nominal or perturbed validation clip. On test, the output-layer update and RefHead have similar joint MAE (0.17801 and 0.17809~rad across 89,493 shared transitions). RefHead attains a slightly lower local FK error (8.392 versus 8.405~cm), while the output-layer update falls on two clips and RefHead on six.

\begin{table}[!t]\centering\footnotesize
\caption{Effect of post-training update scope on validation}\label{tab:update-scope}
\setlength{\tabcolsep}{3pt}
\begin{tabular}{lrrrrrr}\toprule
 & \multicolumn{3}{c}{Nominal} & \multicolumn{3}{c}{Perturbed} \\
\cmidrule(lr){2-4}\cmidrule(lr){5-7}
Update scope & Done/70 & MAE & FK & Done/70 & MAE & FK \\ \midrule
RefHead & 70 & 0.1595 & 7.693 & 70 & 0.1606 & 7.738 \\
DiT output layer & 70 & 0.1594 & 7.648 & 70 & 0.1610 & 7.824 \\
Full DiT, epoch 2 & 69 & 0.1616 & 7.735 & 70 & 0.1632 & 7.887 \\
\bottomrule\end{tabular}
\end{table}

\begin{figure}[!tb]\centering
\includegraphics[width=\columnwidth]{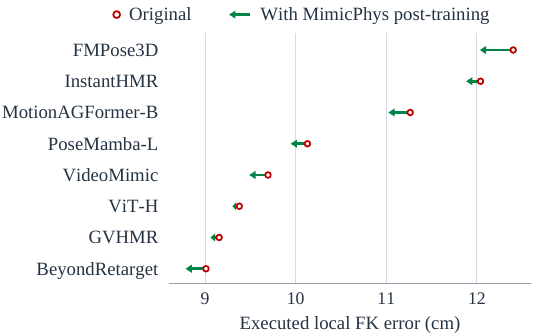}
\caption{Execution-supervised RefHead lowers local FK error for all eight generators. Each arrow runs from the original reference (red) to the corrected reference (green) under the same tracker.}\label{fig:gains}
\end{figure}

\subsection{Adapting exported references}\label{sec:transfer}
For each frozen generator, we train two adapters for four epochs, one with pose-only supervision and one with execution feedback. We select on validation and compare both with the original reference on their common test frames. Execution feedback lowers joint MAE and local FK for all eight generators (Fig.~\ref{fig:gains}). Averaging the eight paired gains within each video before resampling gives a mean FK reduction of 0.195~cm (95\% CI 0.168 to 0.222). 

Compared with pose-only RefHead, seven generators improve on both metrics, with an eight-generator mean FK gain of 0.037~cm (0.013 to 0.062). InstantHMR is the exception. Its pose-only adapter has lower local FK error than its execution-supervised adapter (11.715 versus 11.882~cm). Across the same 451 videos for eight generators, the original, pose-only and execution-supervised references yield 123, 128 and 98 falls per 3,608 executions. Relative to the originals, the execution-supervised adapters reduce the fall rate by 0.69 percentage points (95\% CI 0.11 to 1.30).

\section{Conclusion}

We presented \textbf{MimicPhys}, an execution-aware framework that unrolls a tracking controller inside a differentiable world model to trace downstream pose and balance errors back to earlier humanoid reference poses. By capturing how early pose choices shape subsequent state evolution and stability, this supervision refines either the output layer of a video-conditioned generator or a plug-and-play \texttt{RefHead} adapter for frozen baselines. Across AIST++ dance benchmarks in MuJoCo Warp, MimicPhys achieves the lowest tracking errors and ties for the fewest falls, while post-training consistently improves executed accuracy and reduces falls across all eight comparison methods. 

\clearpage
\raggedbottom
\bibliographystyle{plainnat}
\bibliography{references}
\end{document}